\documentclass[letterpaper]{article} 
\usepackage{aaai2027}  
\usepackage[hyphens]{url}  
\usepackage{graphicx} 
\usepackage{natbib}  
\usepackage{caption} 
\usepackage{algorithm}
\usepackage{algorithmic}

\usepackage{newfloat}
\usepackage{amssymb}
\usepackage{listings}
\DeclareCaptionStyle{ruled}{labelfont=normalfont,labelsep=colon,strut=off} 
\floatstyle{ruled}
\newfloat{listing}{tb}{lst}{}
\floatname{listing}{Listing}

\usepackage{booktabs}
\usepackage{pifont}
\usepackage{amsmath}

\newcommand{\rv}[1]{#1}

\title{Spot, Spell, Score: Rule-Aligned Fine-Grained Figure Skating Assessment}
\author{Han Hu, Dongheng Lin, Jianbo Jiao}
\affiliations{
The MIx Group, School of Computer Science, University of Birmingham, UK\\
\{hxh347, dxl594\}@student.bham.ac.uk, j.jiao@bham.ac.uk
}

\begin{document}

\maketitle

\begin{abstract}
Automatic figure skating assessment is dominated by end-to-end regression, where a model watches an entire program and predicts its final score in a single step.
Official judging works differently: the technical element score (TES) is assembled element by element, the exact identity of each element determines a base value fixed by the rulebook, and only execution quality is left to judgment.
Direct regression therefore entangles a value that should be looked up with a quality that should be assessed.
We present a rule-aligned framework that restores this structure: it \emph{spots} each element, \emph{spells} its exact name among 205 rule-defined categories, retrieves the corresponding base value from the official table rather than predicting it, and \emph{scores} execution separately.
Naming each element exactly poses two challenges, one temporal and one structural: the decisive evidence, such as a single rotation, can be briefer than the temporal resolution of program-level features, and the 205 names form a long-tailed vocabulary whose members share
components and ordinal relations.
We address them with Temporal Foveation, which re-examines localised jumps and spins at sub-second density, and the Atom Patch, which injects compositional and ordinal structure into name prototypes.
A separate audio-visual branch with an explicit rhythm representation predicts the program component score (PCS).
On the figure skating benchmark FineFS, our method achieves state-of-the-art performance on all TES metrics and most PCS metrics, and produces an auditable score sheet of segments, exact names, base values, and execution grades.
\rv{The project page is at: \url{https://happy-new-bears.github.io/spot-spell-score/}.}
\end{abstract}



\section{Introduction}

When a figure skater lands a jump, the first response is not a number but a name: the technical panel calls it, for instance, a triple Axel. Under the scoring system of the International Skating Union (ISU), each called element has a base value (BV) listed in the official Scale of Values, while judges separately assess its grade of execution (GOE)\rv{: each judge grades the execution on a scale from $-5$ to $+5$, and the averaged grade is converted into GOE points in proportion to the BV}.
The BV and GOE are combined element by element to form the technical element score (TES).
Most automatic scoring models proceed differently: they watch the complete program and predict its score directly.
They do not need to say when each element occurred, what it was, or how well it was performed.
\emph{How close can a machine come to scoring a program the way officials do, rather than merely predicting its final score?}
This paper is our attempt at an answer.

\begin{figure*}[t]
\centering
\includegraphics[width=\textwidth]{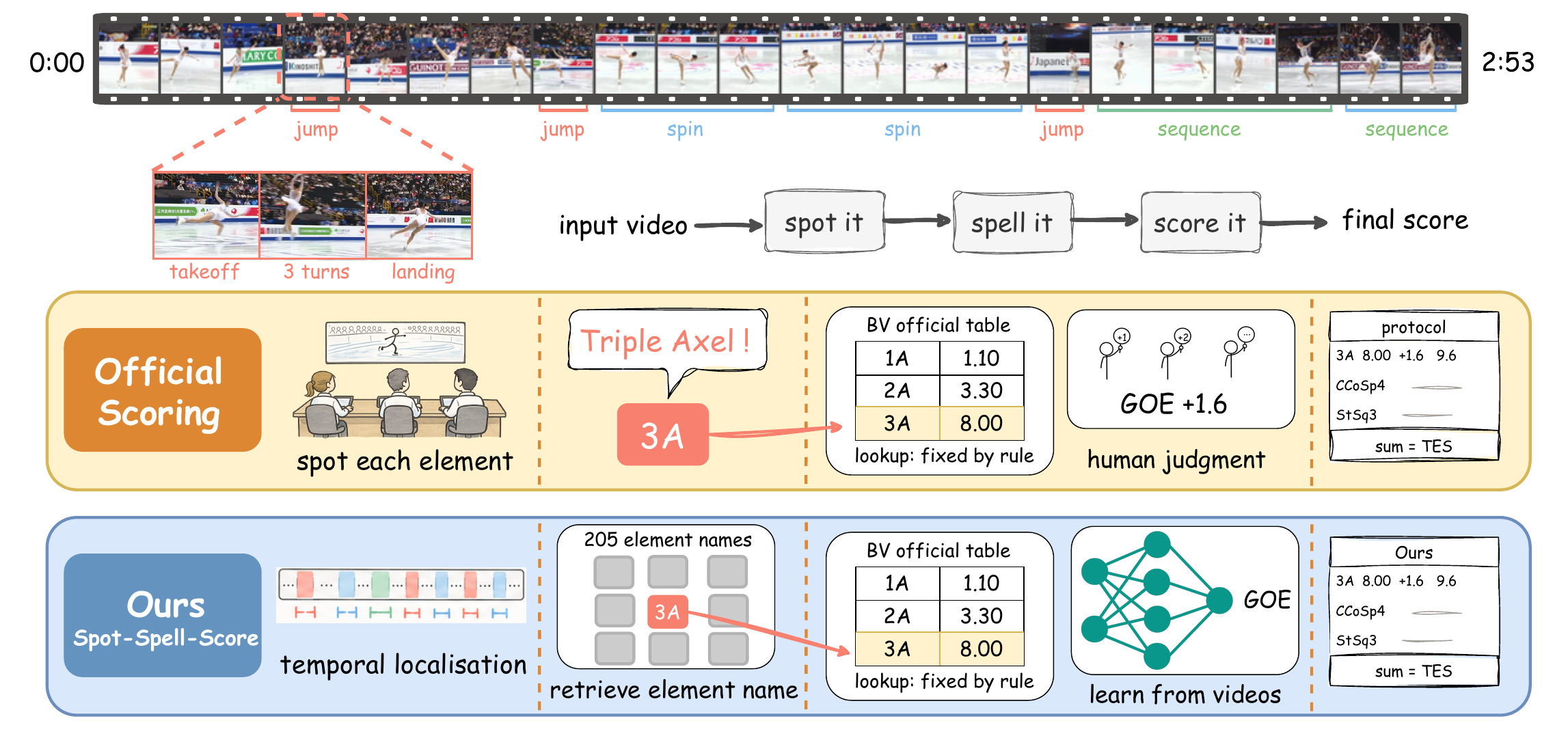}
\caption{Our Spot--Spell--Score pipeline mirrors the judging protocol used to compute TES:  find each element, name it exactly, look up its BV in the official table, and grade execution. }
\label{fig:teaser}
\end{figure*}

The element name does more than describe what happened: it determines the BV used to calculate TES.
To see how much this matters, we take the ground-truth element names from FineFS \citep{ji2023lusd}, look up their BVs, and add them without using GOE or video features.
These BV-only totals have a Spearman correlation of 0.93 with the official TES.
A related result was reported on Fis-V, where BV lookup from supplied element names reached a correlation of 0.76 \citep{rai2025rcs}.
Why can BV lookup alone track TES so closely? The answer lies in how TES is constructed.
Official scoring follows a chain: find each element, name it exactly, retrieve its BV from the rulebook, judge how well it was performed, and assemble the TES.
Exact naming is the link between what happened on the ice and the value that enters the score.
These element-level decisions do not simply explain a final score after it has been produced. They are the units from which TES is built, allowing each element's contribution to be inspected separately.
Figure~\ref{fig:teaser} places this scoring protocol beside our system.

Computer vision has mostly entered the task from the far end of this chain. Most action quality assessment (AQA) models treat several minutes of skating as one long signal and predict the final score directly \citep{xu2019mslstm,xu2022gdlt,xia2023skatingmixer,xu2025mlavl}. Recent figure-skating models also use element-level information, but that information enters as supplied names, localisation cues, or coarse categories predicted alongside the score \citep{ji2023lusd,rai2025rcs,wang2025mambapyramid}. The rulebook has already done part of the scoring. Every exact element name maps to a BV fixed for the season. Once the name is known, the correct BV comes from a single table lookup. Yet direct TES regression folds this rule-fixed value and execution quality into the same prediction. So what is missing is not a better regressor. It is the middle link between the video and the rulebook. Our system brings this missing link back into the task and makes it necessary for the score. It finds each element, predicts its exact name, uses that name to retrieve the corresponding BV from the official table, and assesses execution separately. The TES is not predicted in one leap. It is built element by element, and every link can be evaluated on its own.

The missing link sounds simple: recover each element's exact name from the video. In practice, two problems stand in the way, and existing approaches leave both unresolved. The first difficulty is \emph{time}. Some elements last half a minute. Others are over in a second. A step sequence keeps going long enough for a model to watch it unfold. A jump leaves the ice, turns three or four times, and lands before that second is up, and a single rotation, in a jump or a spin, passes in a fraction of it. Yet program-level representations commonly describe both at one feature per second. That rate is sufficient for a sequence but too coarse for jumps and spins. The sequence remains visible across many features, whereas a rotation that changes the exact name of a jump or spin may occur within a single feature.
The second difficulty is \emph{structure}. FineFS contains more than 200 exact element names, and their frequencies form a long tail. Other figure-skating datasets are annotated at a comparable scale \citep{liu2023mmfs,ding2024twomaf}. Yet the names are related rather than independent. A quadruple jump may be rare, but the same jump type often appears as a double or triple. The complete name may be rare, but its parts recur across many other names. A useful representation should keep these relationships visible. A flat label space is blind to all of this. It does not show which names share a jump type or differ by one rotation. The long tail gives a rare name few examples of its own. A flat label space provides no explicit way to support it with evidence from related common names.

Our model follows the official scoring chain. It \emph{spots} each element, \emph{spells} its exact name, and \emph{scores} how well it was done. Temporal Foveation restores detail in time through dense sub-second views of spotted jumps and spins, together with their broader localisation context. The Atom Patch restores structure to element-name representations through shared parts and the rule-defined order of rotation counts and technical levels. Evidence learned from common names can therefore support related rare names. Once the exact name is known, the corresponding BV comes from the official table. This value is looked up, not predicted. GOE is assessed separately. TES then follows from the two according to the rulebook's own arithmetic. The three stages produce measurable intermediate outputs: a segment, an exact name, and a GOE. The program component score (PCS) is handled separately by an audio-visual branch that models how the skating relates to the music and represents rhythm explicitly.

Our contributions are summarised as follows:
\begin{itemize}
\item We formulate fine-grained figure skating assessment as a rule-aligned Spot--Spell--Score chain that uses each exact name to retrieve its BV from the official table rather than predicting it. Its three links remain separately measurable: localisation, exact naming, and execution grading.
\item We propose \emph{Temporal Foveation}, which restores sub-second detail in time, and the \emph{Atom Patch}, which restores structure to element-name representations through shared parts and the rule-defined order of rotation counts and technical levels.
\item We introduce a separate audio-visual branch that represents rhythm explicitly for PCS prediction.
\item The proposed approach obtains the best results on every TES metric and on most PCS
metrics on the FineFS benchmark. We further report exact-name prediction accuracy over the full
205-name vocabulary.
\end{itemize}

\section{Related Work}

\paragraph{Action quality assessment and figure-skating scoring.}
\emph{Program-level assessment.} Long-form AQA systems for figure skating and
related judged sports model the complete routine and regress its final marks
\citep{xu2019mslstm,zeng2020actionnet,xu2022gdlt}. Later methods add commentary,
instructions, or language guidance, but still treat the final score as the main
prediction target \citep{du2024sgn,zhou2024cofinal}.
\emph{Structured figure-skating assessment.} IRIS, LUSD-Net, and Mamba Pyramid
expose intermediate structure through action segments, localisation, element
categories, or element-level scores
\citep{matsuyama2023iris,ji2023lusd,wang2025mambapyramid}. RCS comes closest to
the official scoring path because it uses supplied element names to retrieve
official BVs and learns GOE from rubric text \citep{rai2025rcs}. We retain its
separation of BV and GOE, but turn exact-name recovery into a required visual
task. RFSJ and FSBench complement
this line through isolated-jump score annotations and multimodal technical
analysis \citep{li2023rfsj,gao2025fsbench}. Beyond figure skating, related AQA
work also develops more interpretable forms of scoring
\citep{yu2021core,tang2020usdl,dong2026uilaqa,okamoto2024neurosymbolic,li2026finegrade}.
These studies motivate structured outputs, but our remaining gap is specific to
figure-skating rules. To our knowledge, no system recovers exact names from
complete-routine video and uses them to drive the official BV lookup. Our
pipeline makes the recovered name the link between visual recognition and
scoring.

\paragraph{Fine-grained recognition in time and structure.}
\emph{Time.} Fine-grained AQA and sports parsing decompose routines into
semantic steps; high-resolution spotting and temporal localisation resolve their
boundaries
\citep{xu2022finediving,xu2024fineparser,xu2025unifineparser,shao2020finegym,liu2021mcfs,xarles2024tdeed,zhang2022actionformer,shi2023tridet}.
This solves where an element occurs, whereas exact naming requires evidence
inside that interval. Temporal Foveation builds on localised jumps and spins and
rereads their intervals at a sub-second rate without discarding program context.
\emph{Structure.} Vision-language models connect visual evidence with text, and
compositional recognition shares evidence through reusable parts
\citep{radford2021clip,wang2024qwen2vl,nagarajan2018operators,huang2024troika}.
Ordered label sets have also been studied, although neighbouring values are
still represented independently \citep{lin2025whattime}. These lines supply
semantics, composition, and order separately, but an exact skating name requires
all three. A flat classifier hides these relationships. The Atom Patch retains
text-prototype retrieval and adds shared components together with rule-defined
ordinal relations.

\paragraph{Audio-visual modelling for program components.}
Audio-visual learning exploits cross-modal correspondence for source
separation~\citep{hu2025audio} and sound-source localisation~\citep{hu2026whence}.
Audio-visual figure-skating methods fuse music with visual features and rely on
the fusion network to learn their relation
\citep{xia2023skatingmixer,zeng2024pamfn,xu2025mlavl}. Mamba Pyramid instead
separates a visual TES stream from an audio-visual PCS stream
\citep{wang2025mambapyramid}. We retain this rule-aligned routing and focus on
how rhythm is represented within PCS. Recent beat-aware methods use audio to
segment actions or tokenise audio and motion along detected beat boundaries
\citep{wang2025beats,wang2026beatscore}. Our branch instead transfers a
phase-based rhythm representation from dance generation. It describes continuous
position within the beat cycle rather than treating detected boundaries as the
representation itself.

\section{Method}

\subsection{Overview}

\begin{figure*}[t]
\centering
\includegraphics[width=\textwidth]{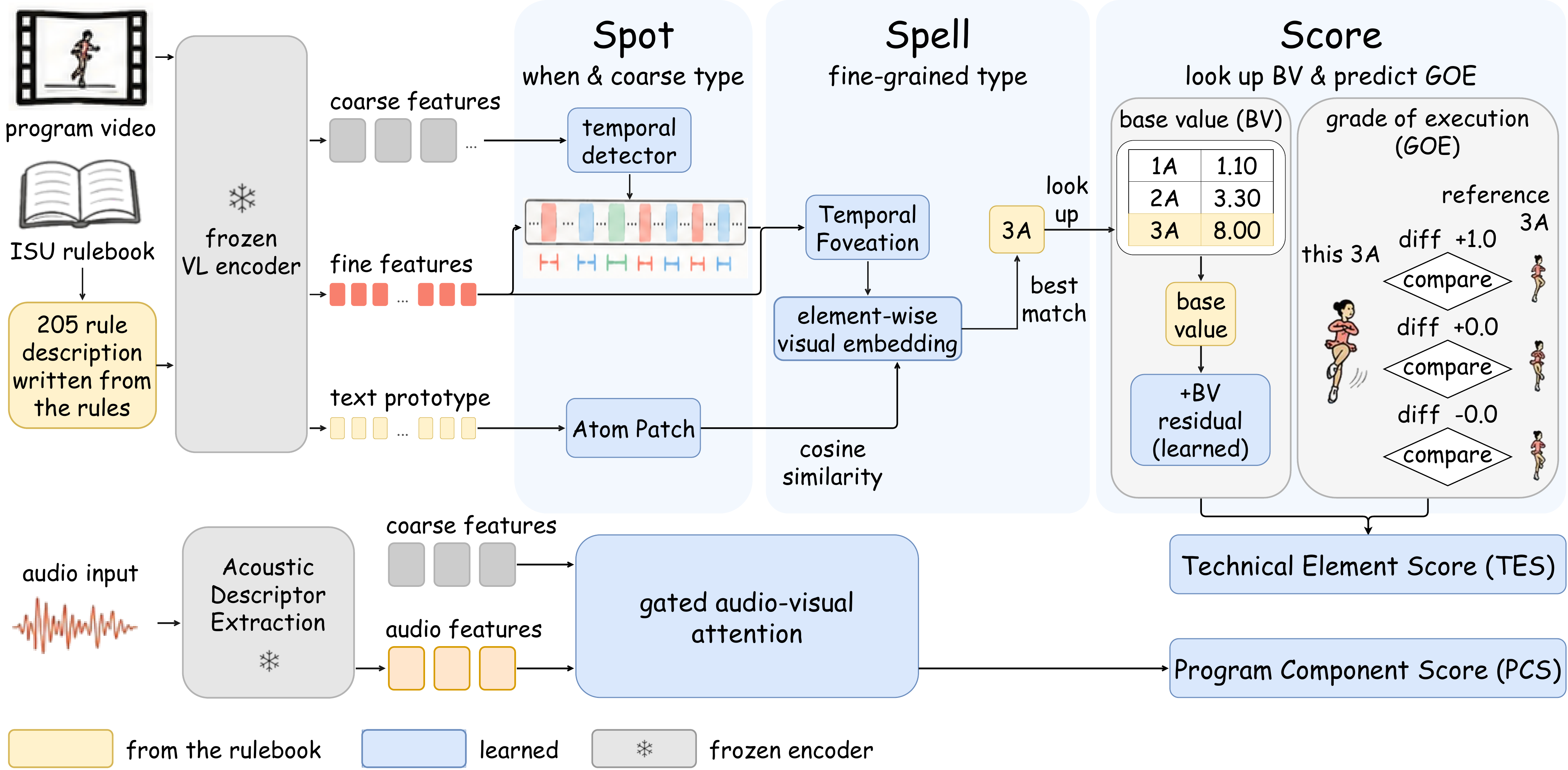}
\caption{Overview of the rule-aligned framework. The TES branch runs \emph{Spot}, \emph{Spell}, and \emph{Score} from video alone, and a separate PCS branch reads video and music.}
\label{fig:overview}
\end{figure*}

Given a program video $V$ and its accompanying music track $A$, our framework outputs the predicted technical element score (TES) and program component score (PCS). Two branches produce them: the TES branch receives only the video, whereas the PCS branch receives both the video and its music track. Figure~\ref{fig:overview} shows how the two branches process their respective inputs to predict TES and PCS.

A frozen video-language encoder maps $V$ to a context bank $X^{c}\in\mathbb{R}^{T\times D}$ and a detail bank $X^{d}\in\mathbb{R}^{5T\times D}$. The former contains one embedding per second, while the latter contains one embedding every $0.2$ seconds. The TES branch follows the Spot--Spell--Score chain:
\begin{equation}
\begin{aligned}
X^{c}
&\xrightarrow{\ \textit{Spot}\ }
\widehat{\mathcal{S}}
=
\left\{
(\hat{t}^{s}_{i},\hat{t}^{e}_{i},\hat{k}_{i})
\right\}_{i=1}^{\hat{N}},
\\
(\widehat{\mathcal{S}},X^{c},X^{d})
&\xrightarrow{\ \textit{Spell}\ }
\widehat{\mathcal{C}}
=
\left\{
\mathcal{C}_{i}
\right\}_{i=1}^{\hat{N}},
\\
(\widehat{\mathcal{S}},\widehat{\mathcal{C}},X^{c},X^{d})
&\xrightarrow{\ \textit{Score}\ }
\widehat{\mathcal{E}}
=
\left\{
\hat{v}_{i}
\right\}_{i=1}^{\hat{N}},
\\
\widehat{\mathrm{TES}}
&=
\sum_{i=1}^{\hat{N}}\hat{v}_{i}.
\end{aligned}
\end{equation}
Here, $\hat{N}$ denotes the fixed number of scoring elements selected by \emph{Spot}: $\hat{N}=12$ for free skating and $\hat{N}=7$ for a short program. The set $\widehat{\mathcal{S}}$ contains these selected scoring elements. Each scoring element $i$ is represented by its predicted start time $\hat{t}^{s}_{i}$, end time $\hat{t}^{e}_{i}$, and coarse category $\hat{k}_{i}$. Given the predicted execution interval $[\hat{t}^{s}_{i},\hat{t}^{e}_{i}]$, \emph{Spell} returns $\mathcal{C}_{i}$, a ranked list of candidates for the element's exact name. \emph{Score} uses $\mathcal{C}_{i}$ to retrieve the corresponding BV from the official table and predicts GOE from the visual evidence of the element's execution. The retrieved BV and predicted GOE contribution are combined according to the official scoring rule to obtain $\hat{v}_{i}$, the predicted technical score of scoring element $i$.

The PCS branch operates on the whole program and regresses the PCS value from the visual context and music.
\begin{equation}
(X^{c},A)
\xrightarrow{\ \textit{PCS\ regression}\ }
\widehat{\mathrm{PCS}}.
\end{equation}

\subsection{Spot}

\emph{``The technical panel finds each element as it happens.''}

\emph{Spot} takes the context bank $X^{c}$ as input and outputs
$\widehat{\mathcal{S}}$, which contains the predicted start time, end
time, and coarse category of each scoring element. The scoring elements
considered in this work fall into three coarse categories:
$\mathcal{K}=\{\text{jump},\text{spin},\text{sequence}\}$.

We use an ActionFormer-style anchor-free temporal detector
\citep{zhang2022actionformer} to localize elements from $X^{c}$. At
each temporal location of its feature pyramid, the detector regresses
the distances to the start and end boundaries of a candidate scoring
element.

For coarse classification, each category $k\in\mathcal{K}$ has one
rulebook-guided visual description $d_k$. A frozen text encoder maps
$d_k$ to a normalized prototype $p_k$. Given the normalised visual
feature $z_{\ell,t}$ at location $t$ of pyramid level $\ell$, its
category score is the cosine similarity
\begin{equation}
\label{eq:spot_prototype}
p_k
=
\frac{E_{\mathrm{text}}(d_k)}
{\left\|E_{\mathrm{text}}(d_k)\right\|_2},
\qquad
s_{\ell,t,k}
=
\left\langle z_{\ell,t},p_k\right\rangle.
\end{equation}
We train the category scores with focal loss and the boundary distances
with Smooth L1 loss.

\subsection{Spell}

\emph{``\dots and calls its exact name, which fixes the element's base value.''}

For each scoring element $i$, \emph{Spot} predicts its execution
interval $I_i=[\hat{t}^{s}_{i},\hat{t}^{e}_{i}]$ and coarse category
$\hat{k}_{i}$. The context features within $I_i$ are
$X^{c}_{I_i}$. For jumps and spins, \emph{Spell} also uses the detail
features $X^{d}_{I_i}$. From these category-specific visual features,
\emph{Spell} outputs $\mathcal{C}_i$, a ranked list of candidate fine
categories, \textit{i.e.} exact element names. The lists for all scoring elements form
$\widehat{\mathcal{C}}=\{\mathcal{C}_i\}_{i=1}^{\hat{N}}$.
The fine-grained label set $\mathcal{F}$ contains $205$ exact element
names. Each name has a corresponding BV in the official table.

We formulate exact-name prediction as prototype retrieval rather than
conventional classification. For each fine category
$f\in\mathcal{F}$, we construct a rulebook-guided visual description
$d_f$. We encode $d_f$ as a normalised text prototype $p_f$ with the
same frozen text encoder and normalisation as
Equation~\eqref{eq:spot_prototype}. Let $x_i$ denote the normalised
visual feature of scoring element $i$. Under the predicted coarse
category $\hat{k}_i$, the candidate set is
$\mathcal{F}_i=\{f\in\mathcal{F}\mid
\operatorname{coarse}(f)=\hat{k}_i\}$. We compute the cosine
similarities and rank the candidates as
\begin{equation}
\begin{aligned}
s_{i,f}
&=
\left\langle x_i,p_f\right\rangle,
\qquad f\in\mathcal{F}_i,
\\
\mathcal{C}_i
&=
\left[
f_{i,1},f_{i,2},\ldots
\right],
\\
s_{i,f_{i,1}}
&\geq
s_{i,f_{i,2}}
\geq \cdots.
\end{aligned}
\end{equation}
Here, $f_{i,r}\in\mathcal{F}_i$ is the candidate at rank $r$.

\begin{figure}[t]
\centering
\includegraphics[width=\columnwidth]{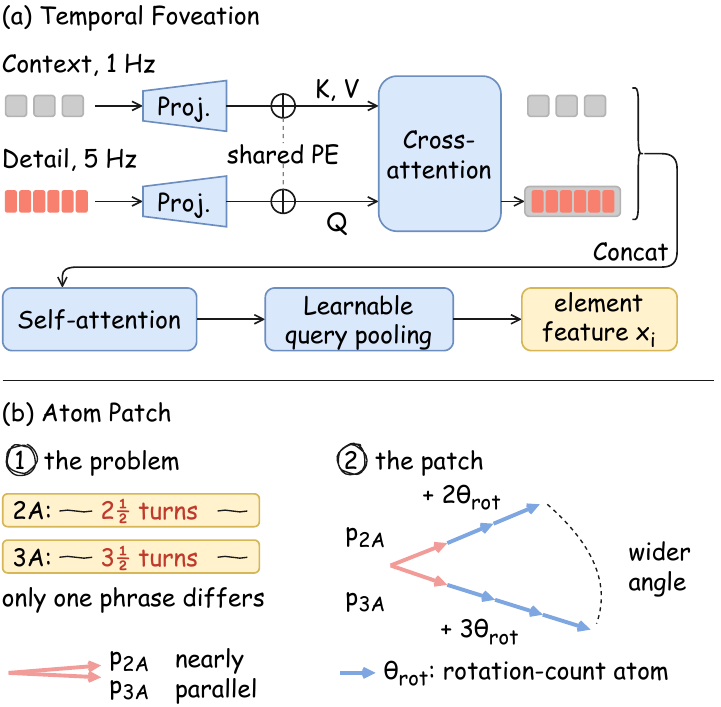}
\caption{The two mechanisms in \emph{Spell}. (a) Temporal Foveation fuses dense and coarse tokens on one shared time axis and pools them into $x_i$. (b) The Atom Patch scales a shared rotation-count vector by the number of rotations.}
\label{fig:spell_design}
\end{figure}

Figure~\ref{fig:spell_design} illustrates how Temporal Foveation
constructs $x_i$ and how the Atom Patch refines the text prototypes.

\paragraph{Temporal Foveation.}
For each spotted jump or spin, we construct two feature streams. The context
stream uses the localisation features that encode the whole program at
one hertz. The detail stream uses $X^{d}$ within the element's execution
interval. The detail tokens attend to the context tokens to combine
sub-second evidence with the temporal context established during
localisation. We then concatenate the two streams and apply one
self-attention layer. A learnable token pools the resulting sequence into
the element-level visual feature $x_i$. Both streams receive positional
encodings computed from their timestamps on a shared temporal coordinate
system. This allows the model to align each detail token with its
corresponding context token. Jumps and spins use both streams, whereas
step sequences use only the context stream.

\paragraph{Atom Patch.}
Neighbouring fine categories can have nearly identical text
descriptions. For example, the double Axel (2A) and triple Axel (3A)
differ by one full rotation, although their text descriptions may
differ only in rotation count. A frozen text encoder may therefore produce highly similar
prototypes that fail to reflect this visual difference. The left panel
of Figure~\ref{fig:proto_heatmap} visualises the pairwise cosine
similarities among all frozen text prototypes and directly shows this
crowding. Yet crowding is only part of the problem. These categories
are not merely similar; they follow a rule-defined order. In particular,
3A is exactly one rotation above 2A rather than an unrelated class.
To represent both shared composition and ordinal structure, we define a
set of rule-guided atoms for the fine categories. These atoms describe
rotation counts, technical levels, and other shared attributes. An Atom
Patch is a category-specific additive correction constructed from these
atoms.

Each rule-guided atom $a$ is assigned a learnable vector
$\theta_a\in\mathbb{R}^{D}$, initialized to zero. Consider the
rotation-count atom, whose learnable vector is
$\theta_{\mathrm{rot}}$. Its numerical coefficient is read directly
from the exact element name. For 2A and 3A, these coefficients are $2$
and $3$, respectively. Their rotation-count contributions are
\begin{equation}
\Delta p_{\mathrm{2A}}^{\mathrm{rot}}
=
2\theta_{\mathrm{rot}},
\qquad
\Delta p_{\mathrm{3A}}^{\mathrm{rot}}
=
3\theta_{\mathrm{rot}}.
\end{equation}
Thus, each additional rotation contributes one more copy of the same
learnable vector. The rotation-count term is one component of the Atom
Patch. We sum the contributions of all relevant atoms to obtain the
category-specific Atom Patch $\Delta p_f$. We then add this patch to the
frozen text prototype:
\begin{equation}
\widetilde{p}_f
=
\operatorname{Norm}\!\left(p_f+\alpha\Delta p_f\right).
\end{equation}
Here, $\alpha$ controls the patch magnitude. Since every atom vector
starts at zero, the refined prototype initially equals the frozen text
prototype.

\begin{table*}[t]
\centering
\small
\setlength{\tabcolsep}{6pt}
\begin{tabular}{@{}l|cc cc cc@{}}
\toprule
& \multicolumn{2}{c}{Free skating} & \multicolumn{2}{c}{Short program} & \multicolumn{2}{c}{Overall} \\
\cmidrule(lr){2-3}\cmidrule(lr){4-5}\cmidrule(lr){6-7}
Method & SRCC$\uparrow$ & MSE$\downarrow$ & SRCC$\uparrow$ & MSE$\downarrow$ & SRCC$\uparrow$ & MSE$\downarrow$ \\
\midrule
\multicolumn{7}{@{}l}{\emph{Technical element score (TES)}} \\
MS-LSTM \citep{xu2019mslstm}          & 0.690 & 182.316 & 0.617 & 60.300 & 0.855 & \underline{102.536} \\
GDLT \citep{xu2022gdlt}               & 0.658 & 358.695 & 0.574 & 129.436 & 0.805 & 208.795 \\
TSA \citep{xu2022finediving}          & 0.483 & 604.143 & 0.444 & 175.810 & 0.545 & 324.079 \\
LUSD-Net \citep{ji2023lusd}           & 0.713 & 242.694 & 0.668 & \underline{54.354} & \underline{0.859} & 119.549 \\
Mamba Pyramid \citep{wang2025mambapyramid} & \underline{0.762} & \underline{131.115} & \underline{0.774} & 581.852 & 0.784 & 425.828 \\
\rv{\textbf{Ours}} & \rv{\textbf{0.830}} & \rv{\textbf{101.723}} & \rv{\textbf{0.812}} & \rv{\textbf{32.286}} & \rv{\textbf{0.929}} & \rv{\textbf{56.322}} \\
\midrule
\multicolumn{7}{@{}l}{\emph{Program component score (PCS)}} \\
MS-LSTM \citep{xu2019mslstm}          & 0.840 & \underline{56.539} & 0.851 & 13.522 & 0.951 & \underline{28.413} \\
GDLT \citep{xu2022gdlt}               & 0.698 & 222.411 & 0.721 & 104.119 & 0.893 & 145.066 \\
TSA \citep{xu2022finediving}          & 0.604 & 516.520 & 0.610 & 188.907 & 0.520 & 302.312 \\
LUSD-Net \citep{ji2023lusd}           & \textbf{0.867} & 78.935 & \underline{0.854} & \underline{13.124} & \underline{0.953} & 35.904 \\
Mamba Pyramid \citep{wang2025mambapyramid} & 0.777 & 70.420 & 0.768 & 18.444 & 0.926 & 36.436 \\
\textbf{Ours}                         & \underline{0.843} & \textbf{47.960} & \textbf{0.892} & \textbf{9.213} & \textbf{0.963} & \textbf{22.625} \\
\bottomrule
\end{tabular}
\caption{Evaluation results on FineFS. We retrain every method on the same train/test split rather than reuse results from the original papers. ``Overall'' pools both program types, and MSE is in the original score range.}
\label{tab:scoring}
\end{table*}

\subsection{Score}

\emph{``Each element's execution is then graded, and the program components are judged separately, to the music.''}

\paragraph{Technical element score.}\label{sec:tes}
For each scoring element $i$, \emph{Spot} provides its predicted
execution interval $I_i$, and \emph{Spell} provides the ranked
exact-name candidates $\mathcal{C}_i$. We use the top-ranked name
$f_{i,1}$ to retrieve its table BV $b_i=B(f_{i,1})$. \rv{For jumps,
$b_i$ is instead the average of the table BVs of the top three
candidates, weighted by their normalised confidences; the GOE base is
weighted in the same way.} The score of each
element contains a corrected BV and a GOE contribution.

Both terms are predicted from an element-level scoring feature $h_i$.
For its visual input, \emph{Score} selects one bank per category: a
temporal encoder processes $X^{d}_{I_i}$ for jumps and spins, and
$X^{c}_{I_i}$ for step sequences. A second temporal encoder processes
the 2D pose features extracted by HRNet~\citep{sun2019hrnet} from the
same interval.
These element-wise features describe the execution itself, but they do
not retain the element's order or relative position within the program.
Such context is important for technical scoring. We therefore augment
them with a condition vector
that encodes the element order, relative position, coarse category, and
other scoring-relevant attributes. The visual, pose, and condition
representations are concatenated and projected into $h_i$.

The retrieved table BV $b_i$ may differ from the ground-truth BV in the
annotation. This discrepancy can arise when \emph{Spell} predicts the
wrong exact name or when execution errors, such as under-rotation or an
incorrect take-off edge, alter the element's BV. We therefore predict a
BV residual $\Delta b_i=r_{\mathrm{BV}}(h_i)$ to account for this
discrepancy.

\rv{\emph{Score} predicts execution grades and converts them to GOE points using ISU rules.}
\rv{Each element's scoring feature $h_i$ supports grade estimation through
comparison with reference examples.} References are training elements with the same exact name, or of
the same coarse category when no such element exists. We estimate \rv{the grade}
from pairwise differences rather than direct regression.
The pairwise head predicts
$\delta(h_i,h_r)$, the \rv{grade} difference between element $i$ and a randomly
sampled reference $r$, whose annotated \rv{grades} are $g_i$ and $g_r$.
\rv{Each annotated grade averages the judges' grades after discarding the highest and lowest.}
We train the pairwise head on both input orders, which uses $g_i-g_r$ as the
target for $(h_i,h_r)$ and $g_r-g_i$ for $(h_r,h_i)$. The pairwise
regression loss is as follows:
\begin{equation}
\begin{aligned}
\mathcal{L}_{\mathrm{pair}}
&=
\left[\delta(h_i,h_r)-(g_i-g_r)\right]^2
\\
&\quad+
\left[\delta(h_r,h_i)-(g_r-g_i)\right]^2.
\end{aligned}
\end{equation}
At inference, we compare the element with ten fixed training references chosen by the same rule.
Each predicted difference is added to the reference example's known \rv{grade}, and the results are averaged\rv{, giving the predicted grade $\hat{g}_i$}.

\rv{The rule factor $m_i$ applies the late-jump bonus ($1.1$) and REP penalty
($0.7$) only to BV. GOE is $0.1\beta_i\hat{g}_i$, where $\beta_i$ excludes
$m_i$ and uses the corrected BV, the highest-value jump for combinations, or
$5$ for choreographic sequences \citep{isu2018sov}.}
The element-level score and TES are
 \begin{equation}
  \begin{gathered}
  \hat{b}_i = b_i+\Delta b_i,
  \\
  \rv{\hat{v}_i = m_i\hat{b}_i+\widehat{\mathrm{GOE}}_i,\quad
  \widehat{\mathrm{GOE}}_i = 0.1\,\beta_i\,\hat{g}_i,}
  \\
  \widehat{\mathrm{TES}}
  =
  \sum_{i=1}^{\hat{N}}\hat{v}_i.
  \end{gathered}
  \end{equation}
Importantly, during both training and inference, \emph{Score} receives
the actual predictions from \emph{Spot} and \emph{Spell}, rather than
ground-truth element intervals or names.

\paragraph{Program component score.}
PCS evaluates the program as a whole. Its criteria cover how the movements
and choreography relate to the rhythm and structure of the accompanying music. We therefore use a
separate program-level branch that receives the visual context $X^{c}$ and
music track $A$ and predicts the scalar $\widehat{\mathrm{PCS}}$. Generic audio
features provide acoustic and beat cues, but they do not explicitly indicate
where each movement occurs within a beat cycle. Inspired by DanceBa's
phase-based rhythm representation \citep{fan2025danceba}, we encode each visual
token's position within the musical beat cycle for program-level
figure-skating assessment.

Let $\tau_t$ be the timestamp of visual token $x_t^{c}$, and let $\beta_j$ and
$\beta_{j+1}$ be its preceding and following beat times. We define its
continuous progress within the beat as $u_t$ and form the rhythm
representation $\rho_t$:
 \begin{equation}
  \begin{aligned}
  u_t
  &=
  \frac{\tau_t-\beta_j}{\beta_{j+1}-\beta_j},
  \\
  \phi_t^{b}
  &=
  2\pi u_t,
  \\
  \phi_t^{m}
  &=
  2\pi\frac{(j\bmod 4)+u_t}{4},
  \\
  \rho_t
  &=
  \big[
  \sin\phi_t^{b},
  \cos\phi_t^{b},
  \sin\phi_t^{m},
  \cos\phi_t^{m},
  \\[-1pt]
  &\quad
  n_t,
  d_t,
  \bar{o}_t,
  o_t^{\max}
  \big].
  \end{aligned}
  \end{equation}
Here, $n_t$ and $d_t$ describe the local beat count and distance to the nearest
beat, while $\bar{o}_t$ and $o_t^{\max}$ describe onset strength. We project
$\rho_t$ and add it to the time-aligned audio and visual tokens. The resulting
audio tokens $H^{a}$, visual tokens $H^{v}$, and a program-level score token
$s_{\mathrm{PCS}}$ are concatenated as
$H=[H^{a};H^{v};s_{\mathrm{PCS}}]$. Several gated joint-attention blocks then
fuse the two streams:
\begin{equation}
H
\leftarrow
H+\mathrm{Attn}(\mathrm{LN}(H))
\odot\mathrm{SiLU}\big(W_g\mathrm{LN}(H)\big).
\end{equation}
The content-dependent gate controls how much of the jointly attended update
each token receives. After the final block, the updated program-level token
$s_{\mathrm{PCS}}$ is passed through a regression head
$r_{\mathrm{PCS}}$, which predicts
$\widehat{\mathrm{PCS}}=r_{\mathrm{PCS}}(s_{\mathrm{PCS}})$.

\section{Experiments}

\subsection{Setup}
We evaluate on FineFS \citep{ji2023lusd}, a figure skating benchmark that
provides raw program videos together with per-element codes, temporal
boundaries, judge grades, and official TES and PCS. We use exactly the same
train-test split as \citet{wang2025mambapyramid}.

We report two evaluation metrics: SRCC and MSE. SRCC is computed as follows:
\begin{equation}
\mathrm{SRCC} =
\frac{\sum_i (r_i-\bar{r})(\hat{r}_i-\bar{\hat{r}})}
{\sqrt{\sum_i (r_i-\bar{r})^2}\sqrt{\sum_i(\hat{r}_i-\bar{\hat{r}})^2}},
\end{equation}
where $r_i$ and $\hat{r}_i$ are the true and predicted ranks of program $i$.
MSE is computed on the raw official scores, so it is measured in
squared score points and directly reflects the actual size of the scoring
error per program.

\subsection{Overall Scoring Results}
Table~\ref{tab:scoring} compares TES and PCS prediction on FineFS. Our method
achieves the best results in every TES column. For PCS, it obtains the lowest
MSE in all three settings and the highest SRCC for short programs and overall.

\subsection{Ablation and Representation Analysis}

\begin{figure}[t]
\centering
\includegraphics[width=\columnwidth]{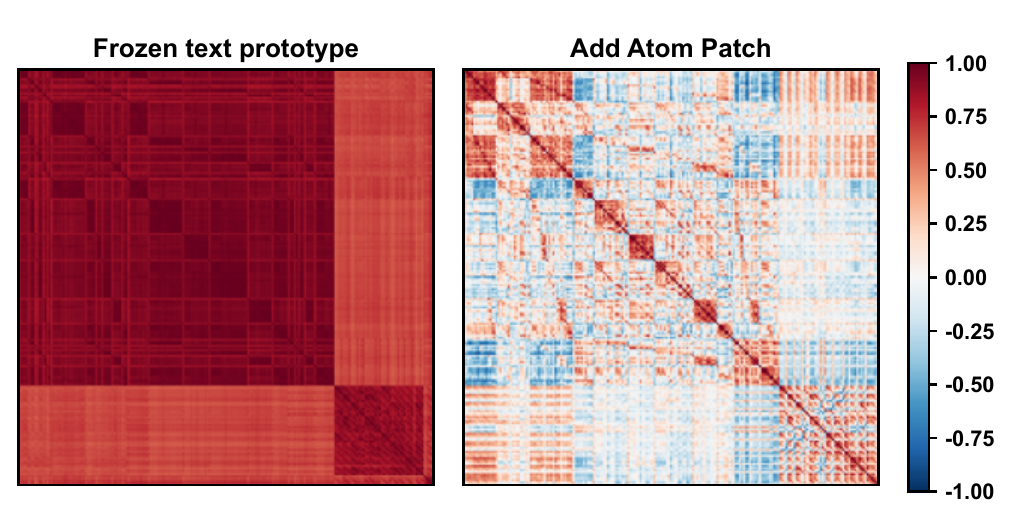}
\caption{Pairwise cosine similarity among all $205$ element prototypes w/o and
w/ Atom Patch. Prototypes are ordered as jumps ($1$--$156$), spins
($157$--$200$), and sequences ($201$--$205$).}
\label{fig:proto_heatmap}
\end{figure}

\begin{figure}[t]
\centering
\includegraphics[width=\columnwidth]{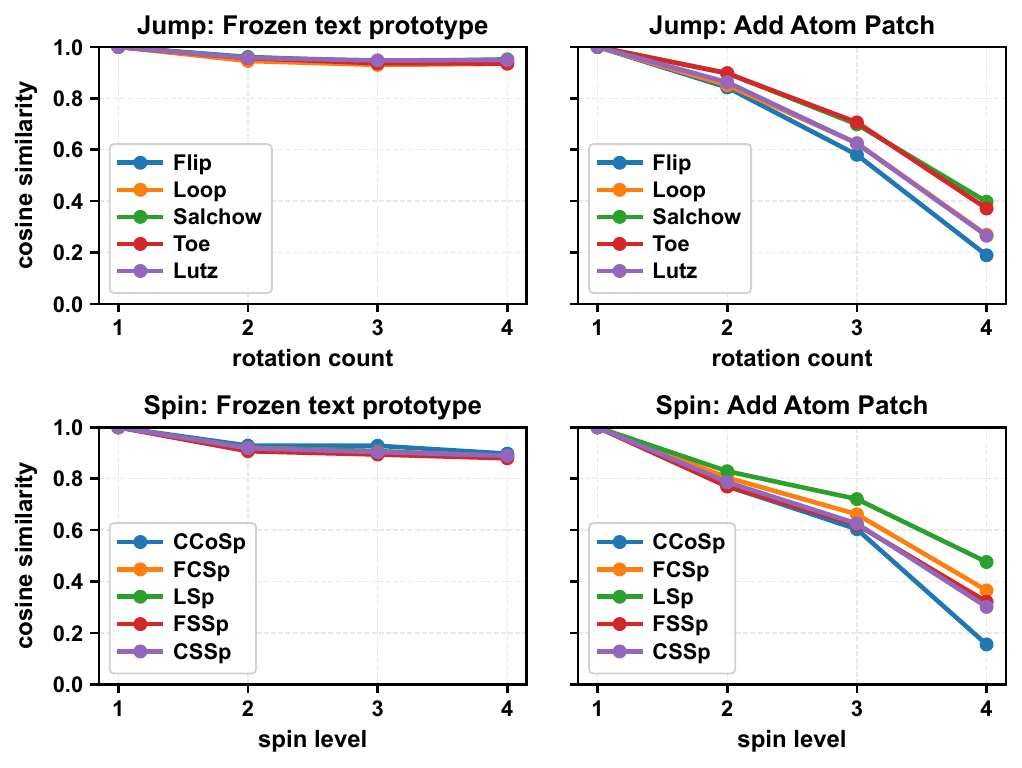}
\caption{Ordinal prototype geometry for jumps (top) and spins (bottom) w/o and w/ Atom Patch. The horizontal axis is rotation count for jumps and technical level for spins.
Within each family, the vertical axis gives the cosine similarity of each ordinal prototype to the prototype at value~1.
}
\label{fig:proto_ordinal}
\end{figure}

\paragraph{Prototype geometry.}
Figures~\ref{fig:proto_heatmap} and~\ref{fig:proto_ordinal} show how Atom Patch
changes the prototype space. The frozen prototypes in
Figure~\ref{fig:proto_heatmap} remain broadly similar, whereas Atom Patch
reveals a clearer block structure. Figure~\ref{fig:proto_ordinal} measures the
similarity of each ordinal prototype (values~1 to~4) to the prototype at
value~1 within each family. The frozen curves remain high and nearly flat.
With Atom Patch, similarity decreases as jump rotation count or spin level
moves farther from the reference. The resulting geometry therefore reflects
rule-defined ordinal distance rather than arbitrary class separation.

\paragraph{Exact-name prediction and TES.}
\rv{Table~\ref{tab:cls} evaluates 205 names: 156 jumps, 44 spins, and 5 sequences.
Zero-shot retrieves the most cosine-similar text prototype within the annotated
coarse category using segment-averaged frozen video features. Its accuracy is low.}
The fully connected classification head gives lower overall spelling accuracy than retrieval.
Table~\ref{tab:score_ablation} also shows that using the fully connected classification head makes TES prediction less accurate for both program types.
Removing Temporal Foveation or Atom Patch lowers \rv{overall} spelling accuracy in Table~\ref{tab:cls}\rv{, and removing Atom Patch also lowers TES performance in
Table~\ref{tab:score_ablation}}.

The Score-stage ablations keep the full spelling outputs fixed.
\rv{Reference-based grading improves both metrics for both program types; BV correction reduces MSE for both and improves free-skating SRCC.} Thus, BV lookup alone is not enough: correcting BV discrepancies and grading execution against references both improve TES prediction.

\begin{table}[t]
\centering
\small
\setlength{\tabcolsep}{1pt}
\begin{tabular*}{\columnwidth}{@{\extracolsep{\fill}}p{0.25\columnwidth} |c c c c c c c c@{}}
\toprule
& \multicolumn{2}{c}{Overall} & \multicolumn{2}{c}{Jump} & \multicolumn{2}{c}{Spin} & \multicolumn{2}{c}{Sequence} \\
\cmidrule(lr){2-3}\cmidrule(lr){4-5}\cmidrule(lr){6-7}\cmidrule(l){8-9}
Mechanism & \shortstack{Top\\1} & \shortstack{Top\\3} & \shortstack{Top\\1} & \shortstack{Top\\3} & \shortstack{Exact\\code} & \shortstack{Family\\only} & \shortstack{Exact\\code} & \shortstack{Family\\only} \\
\midrule
Zero-shot & \rv{6.3} & \rv{16.2} & \rv{0.4} & \rv{0.9} & \rv{3.1} & \rv{4.4} & \rv{32.7} & \rv{67.3} \\
FC head & 51.7 & 77.2 & 36.2 & 61.8 & \underline{\rv{69.8}} & \rv{\underline{90.0}} & \rv{61.9} & \textbf{99.0} \\
w/o Foveation & 59.0 & \underline{\rv{81.4}} & \underline{51.8} & \underline{72.4} & \rv{67.5} & 88.6 & \rv{63.5} & 95.2 \\
w/o Atom Patch & \rv{\underline{59.8}} & \rv{79.1} & \rv{50.8} & \rv{70.3} & \rv{68.4} & \rv{88.5} & \rv{\textbf{70.2}} & \rv{\underline{98.7}} \\
\textbf{Ours} & \textbf{\rv{63.7}} & \textbf{84.7} & \textbf{57.8} & \textbf{78.5} & \textbf{\rv{70.5}} & \textbf{91.6} & \underline{\rv{67.9}} & \rv{98.4} \\
\bottomrule
\end{tabular*}
\caption{\rv{Spelling accuracy (\%) on ground-truth FineFS test segments
over 205 names. For spins and sequences, \emph{Exact code} includes the
difficulty level; \emph{Family only} ignores it.}}
\label{tab:cls}
\end{table}

\begin{table}[t]
  \centering
  \footnotesize
  \setlength{\tabcolsep}{4pt}
  \begin{tabular*}{\columnwidth}{@{\extracolsep{\fill}}p{0.30\columnwidth} |c c c c@{}}
  \toprule
  & \multicolumn{2}{c}{Free skating} & \multicolumn{2}{c}{Short program} \\
  \cmidrule(lr){2-3}\cmidrule(l){4-5}
  Mechanism & SRCC$\uparrow$ & MSE$\downarrow$ & SRCC$\uparrow$ & MSE$\downarrow$ \\
  \midrule

  \multicolumn{5}{@{}l@{}}{\emph{Spell-stage ablations}} \\
  w/o retrieval
  & \rv{0.790} & \rv{125.785} & \rv{0.754} & \rv{41.570} \\
  w/o Foveation
  & \rv{0.788} & \rv{116.530} & \rv{\underline{0.806}} & \rv{\textbf{30.100}} \\
  w/o Atom Patch
  & \rv{\textbf{0.830}} & \rv{116.965} & \rv{0.784} & \rv{37.144} \\

  \midrule
  \multicolumn{5}{@{}l@{}}{\emph{Score-stage ablations}} \\
  w/o BV residual
  & \rv{\underline{0.826}} & \rv{\underline{105.996}} & \rv{\textbf{0.812}} & \rv{33.517} \\
  w/o reference
  & \rv{0.799} & \rv{119.559} & \rv{0.800} & \rv{33.150} \\

  \midrule
  \leavevmode\rv{\textbf{Ours}}
  & \rv{\textbf{0.830}} & \rv{\textbf{101.723}}
  & \rv{\textbf{0.812}} & \rv{\underline{32.286}} \\
  \bottomrule
  \end{tabular*}
  \caption{TES ablations on FineFS. The first block changes the \emph{Spell}
  stage. For each variant, the \emph{Score} stage is retrained with its own
  spelling outputs. The second block changes only the \emph{Score} stage and
  keeps the full spelling outputs fixed.}
  \label{tab:score_ablation}
\end{table}

\section{Conclusion}

We presented a rule-aligned framework for figure-skating assessment that follows the Spot--Spell--Score process for TES (technical element score) and uses a separate audio-visual branch for PCS (program component score).
Temporal Foveation captures fine temporal information for exact-name prediction,
while the Atom Patch models the shared parts and ordinal relations among element names.
These element-level outputs make each TES prediction easy to inspect through its predicted execution intervals, exact names, retrieved BVs, and predicted \rv{grades}.
Experiments on FineFS showed strong TES and PCS performance, with ablation results supporting the contributions of retrieval, Temporal Foveation, and Atom Patch.
The current evaluation is limited to FineFS and its 205-name vocabulary.
Future work will study how the framework generalises to other datasets and rulebook versions.

\clearpage
\section*{\rv{Acknowledgments}}
\rv{This project is partially supported by an Amazon Research Award, EPSRC
Doctoral Landscape Award (DLA) Collaborative Studentships with Industry,
and Allsee Technologies Ltd. 
Computations in this research were partially
performed using the Baskerville Tier 2 HPC service, which was funded by
the EPSRC and UKRI through the World Class Labs scheme (EP/T022221/1)
and Digital Research Infrastructure programme (EP/W032244/1), 
operated by Advanced Research Computing at the University of Birmingham.}

\bibliography{aaai2027}


\end{document}